\documentclass[10pt,twocolumn,letterpaper]{article}

\PassOptionsToPackage{pagenumbers}{iccv}%
\usepackage{iccv}

\usepackage{amsmath,amsfonts,bm}

\def\eqref#1{equation~\ref{#1}}

\newcommand{\appref}[1]{Appendix~\ref{#1}}

\def\1{\bm{1}}

\DeclareMathAlphabet{\mathsfit}{\encodingdefault}{\sfdefault}{m}{sl}
\SetMathAlphabet{\mathsfit}{bold}{\encodingdefault}{\sfdefault}{bx}{n}

\DeclareMathOperator*{\argmin}{arg\,min}

\let\ab\allowbreak

\usepackage{multirow}
\usepackage{colortbl}
\usepackage{placeins}
\usepackage{marvosym}

\newcommand{\correspondingauthor}{\Letter}

\AtEndPreamble{%
  \crefname{figure}{Fig.}{Figs.}%
  \Crefname{figure}{Figure}{Figures}%
  \crefname{table}{Table}{Tables}%
  \Crefname{table}{Table}{Tables}%
  \crefname{section}{Sec.}{Secs.}%
  \Crefname{section}{Section}{Sections}%
  \crefname{subsection}{Sec.}{Secs.}%
  \Crefname{subsection}{Section}{Sections}%
  \crefname{equation}{Eq.}{Eqs.}%
  \Crefname{equation}{Equation}{Equations}%
}

\renewcommand{\appref}[1]{Sec.~\ref{#1}}

\definecolor{lightgrassgreen}{RGB}{218, 242, 208}
\definecolor{optfillblue}{RGB}{3, 10, 89}
\newcommand{\best}[1]{\cellcolor{lightgrassgreen}\textbf{#1}}
\newcommand{\bestlegend}[1]{{\setlength{\fboxsep}{2pt}\colorbox{lightgrassgreen}{\textbf{#1}}}}

\newsavebox{\fitwidthbox}
\newcommand{\fitwidth}[1]{%
  \sbox{\fitwidthbox}{#1}%
  \ifdim\wd\fitwidthbox>\linewidth
    \resizebox{\linewidth}{!}{\usebox{\fitwidthbox}}%
  \else
    \usebox{\fitwidthbox}%
  \fi}

\newenvironment{compactitemize}{\begin{itemize}}{\end{itemize}}

\makeatletter
\renewcommand\paragraph{\@startsection{paragraph}{4}{\z@}%
  {1.25ex \@plus 0.5ex \@minus 0.2ex}%
  {-1em}%
  {\normalfont\normalsize\bfseries}}
\makeatother

\definecolor{iccvblue}{rgb}{0.21,0.49,0.74}
\PassOptionsToPackage{breaklinks,colorlinks,allcolors=iccvblue}{hyperref}%
\usepackage{hyperref}

\title{AnyMEF: Unified Multi-Exposure Fusion with a Flexible Generative Model}

\newcommand{\paperauthors}{Hanyue Lou, Miao Cao, Yibin Huang, Xiaotao Wang, Lei Lei, Guangnan Ye, Boxin Shi}

\author{%
  Hanyue Lou\textsuperscript{1,2,$\ddagger$} \quad
  Miao Cao\textsuperscript{1,3} \quad
  Yibin Huang\textsuperscript{3,$\dagger$} \quad
  Xiaotao Wang\textsuperscript{3} \\
  Lei Lei\textsuperscript{3} \quad
  Guangnan Ye\textsuperscript{4,2} \quad
  Boxin Shi\textsuperscript{1,\correspondingauthor} \\[0.7em]
  \textsuperscript{1}Peking University \quad
  \textsuperscript{2}Shanghai Innovation Institute \\
  \textsuperscript{3}Xiaomi Corporation \quad
  \textsuperscript{4}Fudan University \\[0.5em]
  {\normalsize
   \textsuperscript{\correspondingauthor}\,Corresponding author. \quad
   \textsuperscript{$\dagger$}\,Project lead. \quad
   \textsuperscript{$\ddagger$}\,Work done while interning at Xiaomi.}
}

\hypersetup{%
  pdftitle={AnyMEF: Unified Multi-Exposure Fusion with a Flexible Generative Model},%
  pdfauthor={\paperauthors},%
}

\begin{document}
\twocolumn[{%
\renewcommand\twocolumn[1][]{#1}%
\maketitle
\begin{center}
    \centering
    \captionsetup{type=figure}
    \includegraphics[width=\textwidth]{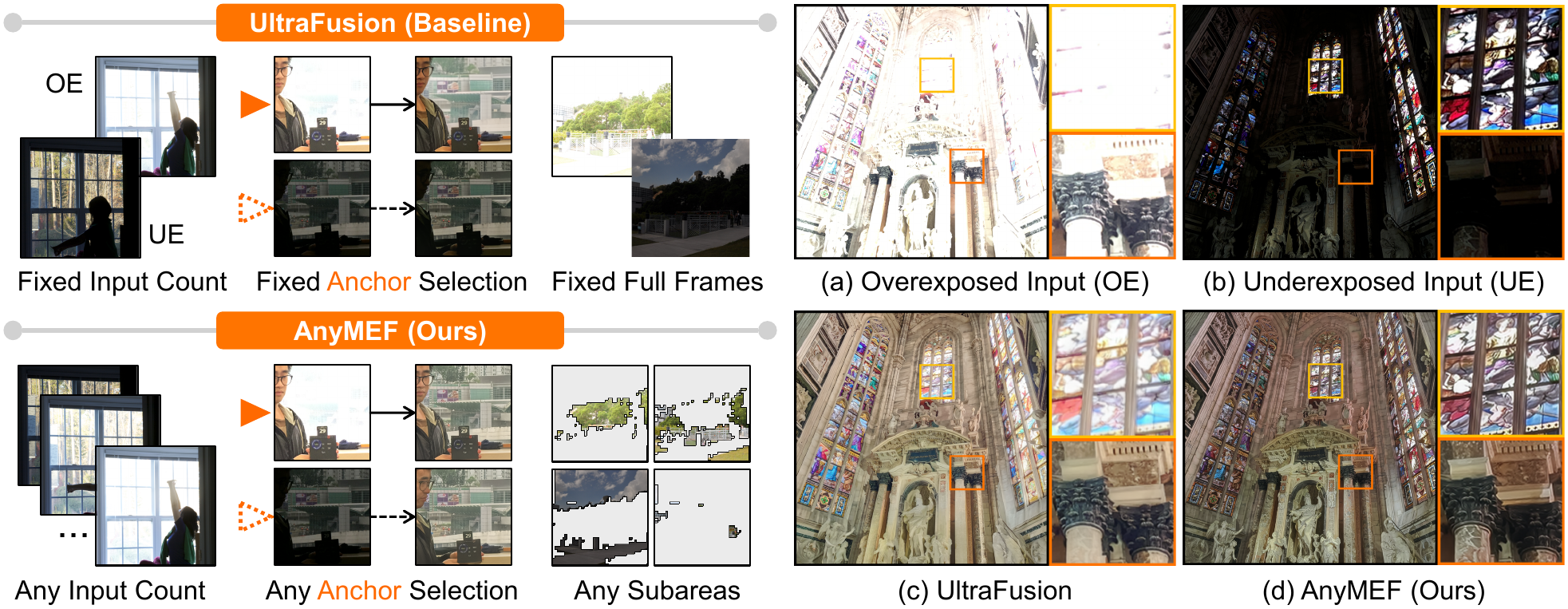}
    \captionof{figure}{Left: Compared to existing methods that are trained for a specific MEF protocol, such as one that assumes the input must be 2 full images with one overexposed (OE) anchor and one underexposed (UE) reference, AnyMEF is a unified model that can take any number of frames as input, set any frame as the anchor without performance degradation, and adaptively route any subarea to the backbone. Right: Qualitative results on UltraFusionPlus. AnyMEF restores more details compared to UltraFusion~\citep{chen2025ultrafusion}.}
    \label{fig:teaser}
\end{center}%
\vspace{0.5em}
}]

\begin{abstract}
Multi-exposure fusion (MEF) combines images captured at different exposure levels for HDR imaging. However, existing MEF methods are typically tailored to specific exposure protocols, limiting their applicability in general scenarios. We formulate MEF as a unified observation-guided enhancement task and present AnyMEF, a generative framework that flexibly supports diverse MEF protocols. Built upon a pretrained generative model with multi-reference capabilities, AnyMEF introduces an extracted-attention-guided fusion mechanism (EAGF) to inject structural information from an arbitrary number of input images. Its synthetic training-data pipeline removes the assumption that the anchor must have a particular exposure, allowing any input frame to be selected as the anchor. In addition, AnyMEF allows adaptively routing image subareas to the transformer backbone, using a minimum-cover token selection and bounding-box cropping strategy at inference time to improve efficiency. Experiments on multiple MEF benchmarks show that AnyMEF significantly outperforms existing methods while requiring only 21\% as many TFLOPs and 5\% as much inference time as UltraFusion.
\end{abstract}

\begin{table*}[t]
    \centering
    \caption{Various input and anchor protocols of existing methods.}
    \label{tab:mef_protocols}
    \fitwidth{%
    \begin{tabular}{lcc}
        \toprule
        Method & Input images & Anchor selection \\
        \midrule
        RealHDRV~\citep{shu2024realhdrv} & 3: Underexposed + Overexposed + Underexposed & OE frame in the middle\\
        HSDS-MEF~\citep{wu2025hsdsmef} & 2: Overexposed + Underexposed & Misalignment not considered \\
        UltraFusion~\citep{chen2025ultrafusion} & 2: Overexposed + Underexposed & Select overexposed\\
        FreeMEF~\citep{qu2026freemef} & Any number of frames & Select middle-exposed\\
        AnyMEF (Ours) & Any number of frames & Any frame \\
        \bottomrule
    \end{tabular}%
    }
\end{table*}

\section{Introduction}

Our world, with dazzling highlights and deep shadows, has a high dynamic range that often exceeds the sensing range of a single camera exposure, causing local regions of an image to be overexposed or underexposed. Facing this challenge, a common solution is Multi-Exposure Fusion (MEF): as illustrated in \cref{fig:teaser}, multiple images are sequentially captured with varying shutter speeds, aperture sizes, or gain settings, and fused into an enhanced output image~\citep{yue2026f2hdr, wu2025hsdsmef,zhu2024tcmoa,qu2026freemef,jiang2023meflut}.

Though similar in spirit, many variants exist for the MEF task. 
We define the \textit{protocol} of an MEF task as the combination of the following information: the number of input images, the exposure sequence used to capture them, and the choice of the anchor image, i.e., the image to which the output is required to be spatially and temporally aligned.

Existing methods summarized in \cref{tab:mef_protocols} are typically trained for a specific protocol, and deviations from it lead to performance degradation.
In practice, however, it is desirable for a single model to be able to utilize additional complementary images when available and flexibly select any input frame as the anchor---for example, the frame in which the target is best focused. This raises a natural question:

\textit{Can we design a unified MEF model that is both powerful and compatible with any protocol?}

In this work, we observe that strong aesthetic priors and multi-reference capabilities of generative models such as FLUX.2~\citep{flux-2-2025} hold promise for this purpose. 
We augment it with an extracted-attention-guided fusion mechanism (EAGF) to inject structural details from any number of input images, and design a synthetic training pipeline based on an observation-guided enhancement formulation, allowing any frame to be selected as the anchor.
Moreover, unlike existing methods that uniformly process full-frame inputs, our method can adaptively route either full frames or a minimal valid token cover encoded via bounding-box cropping to the Transformer backbone, allocating computation where it matters most. Experiments show that the resulting AnyMEF model significantly outperforms existing methods on MEF benchmarks while requiring only 21\% as many TFLOPs and 5\% as much GPU inference time as the existing method UltraFusion.

Our contributions can be summarized as follows:

\begin{compactitemize}
    \item We formulate multi-exposure fusion as an observation-guided enhancement task, unifying it across MEF protocols with any input count, any anchor frame, and any input subarea;
    \item We design an extracted-attention-guided fusion mechanism (EAGF) and a minimum-cover token selection strategy to adapt generative models to this unified task, making their strong generative priors applicable to multi-exposure fusion; and
    \item We propose AnyMEF, a flexible model for the unified task that achieves state-of-the-art performance on multi-exposure fusion benchmarks.
\end{compactitemize}

\section{Related Works}

\paragraph{HDR Imaging.} HDR information exceeding a single image's dynamic range can be restored with many methods including fusing multiple frames~\citep{niu2021hdrgan,kong2024safnet,li2025afunet,yue2026f2hdr}, utilizing additional sensors such as event cameras~\citep{yang2023eventguided,chang20231000fps}, or even hallucinating with generative priors~\citep{liu2026expocm}. HDR imaging algorithms focus on restoring real illuminance relationships, usually with HDR formats as output.

\paragraph{Multi-Exposure Fusion.} MEF algorithms, which output tonemapped images of HDR scenes, have long been used for image quality enhancement~\citep{mertens2007exposure}. Facing the need for robustness in the wild, where ghosting artifacts can be caused by motion and misalignment~\citep{fang2020deghostingiqa, liu2022ghostfree}, a large variety of learning-based methods ranging from ultrafast lookup tables~\citep{jiang2023meflut} and task-customized mixture-of-adapter models~\citep{zhu2024tcmoa} to heavy generative models~\citep{chen2025ultrafusion} have been designed. A limitation of these methods is that they are often specialized to a specific MEF protocol. FreeMEF~\citep{qu2026freemef} allows using any number of images for input via state-space recurrent modeling, but it still limits the anchor frame to be a middle-exposed frame.
Although trained models can be forced to operate on other protocols---for example, a two-image fusion model can be extended to $N$-image fusion through sequential fusion---such out-of-distribution use often degrades performance (\cref{app:sequential-fusion}).

\paragraph{Generative Priors for Image Enhancement.}
Generative models have primarily been developed for high-level tasks such as text-to-image generation, but their strong natural-image priors have increasingly been found useful for low-level image restoration and enhancement. 
This line of research has progressed from diffusion-based approaches~\citep{lin2024diffbir, xu2024boosting, kim2025exploiting,zhang2026diffrestorer} to flow-matching-based generative models~\citep{deng2025fluxir,martin2025pnpflow,fei2026lucidflux}. 
The main challenges in this direction include the fundamental trade-off between perceptual enhancement and fidelity to the original image, as well as the high computational cost of using large base models.
\section{Method}

\subsection{Problem formulation and data synthesis}

Early multi-exposure fusion (MEF) methods formulate the problem as a weighted fusion task, in which spatially varying weight maps are estimated to combine differently exposed images~\citep{mertens2007exposure}. 
Recent works design neural networks to predict explicit fusion weights in feature space~\citep{zhu2024tcmoa,qu2026freemef}, or implicitly fuse features~\citep{wu2025hsdsmef}.
UltraFusion~\citep{chen2025ultrafusion} instead models MEF as a guided inpainting problem, where overexposed regions in an OE image are inpainted with soft guidance from a UE reference. However, this formulation is limited to an OE--UE input pair with the OE image fixed as the anchor.

In this work, we formulate MEF as a unified \textit{observation-guided enhancement task}. Given $N$ multi-exposure images captured at times $t_1,\ldots,t_N$, we assume corresponding ideal HDR images $H_1,\ldots,H_N$. The captured images $O_1,\ldots,O_N$ are degraded observations with unknown degradations $d_i$:

\begin{equation}
O_i = \operatorname{Deg}(H_i,d_i).
\end{equation}

These degradations include exposure errors, motion blur, sensor noise, demosaicing artifacts, defocus blur, and imperfect white balance, with motion blur and sensor noise more common in OE and UE images, respectively.

When $O_k$ is selected as the anchor, the goal is not simply to reconstruct $H_k$. Instead, the model should generate an enhanced image $E_k$ corresponding to the content and viewpoint of $H_k$, with sufficient detail and perceptual quality for LDR display. This may require spatially varying, non-monotonic tone mapping. For example, an illuminated sign in a night scene may be much brighter than its surroundings. Directly preserving this brightness ratio can make the sign unreadable or render the rest of the scene too dark. A better rendering applies separate tone mapping to the sign and its surroundings, allowing both regions to retain sufficient detail, much like the human visual system adapts to different regions when viewing a high-dynamic-range scene.
We hence define the MEF task as:

\begin{equation}
E_k = \operatorname{MEF}\left(\{O_i\}_{i=1}^{N}, k\right).
\end{equation}

The observations need not include both overexposed and underexposed images: they may be all overexposed, all underexposed, or affected by different degradations. An observation $O_i$ need not be a complete image; a spatially local observation, such as a subarea of image patches, can still provide useful guidance. Because brightness and tone mapping are ambiguous, multiple LDR images may be consistent with the content of $H_k$; MEF should produce the most aesthetically pleasing one.

\begin{figure}[t]
    \centering
    \includegraphics[width=\linewidth]{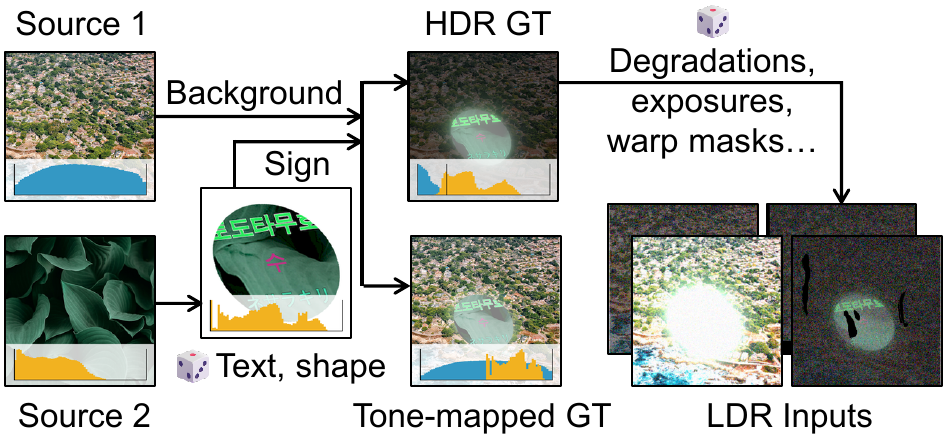}
    \caption{Our data synthesis pipeline, which models non-monotonic tone mapping with synthetic illuminated signs.}
    \label{fig:data-synthesis}
\end{figure}

Based on this formulation, we construct a data synthesis pipeline from high-quality image datasets, as illustrated in \cref{fig:data-synthesis}. We treat each source image, assumed to be properly exposed and color-corrected, as the ground-truth enhanced image $E$. We apply inverse gamma correction and related operations to transform it into a pseudo-HDR representation. We then apply random exposure changes, noise, and blur to this representation to generate input observations $\{O_i\}$.

Since the above operations preserve a monotonic mapping between $H$ and $E$, they cannot model locally non-monotonic tone mapping. We therefore introduce a \textit{synthetic illuminated sign} mechanism. Specifically, we randomly select two source images, use one as the scene background, and turn a randomly cropped geometric region from the other into a text-bearing emissive sign. 
In each training scene, we compose the physical linear HDR input $H$ by setting the sign to be significantly brighter than the background; in the perceptual target $E$, the sign is mapped to a moderate display range so that both the sign and the background are clearly legible. 

Following UltraFusion, we also add random black regions sourced from real optical-flow occlusion masks on Vimeo-90K~\citep{xue2019vimeo} to simulate areas masked by the warp-consistency check, improving robustness to such masks during inference.

\begin{figure*}[t]
    \centering
    \includegraphics[width=\textwidth]{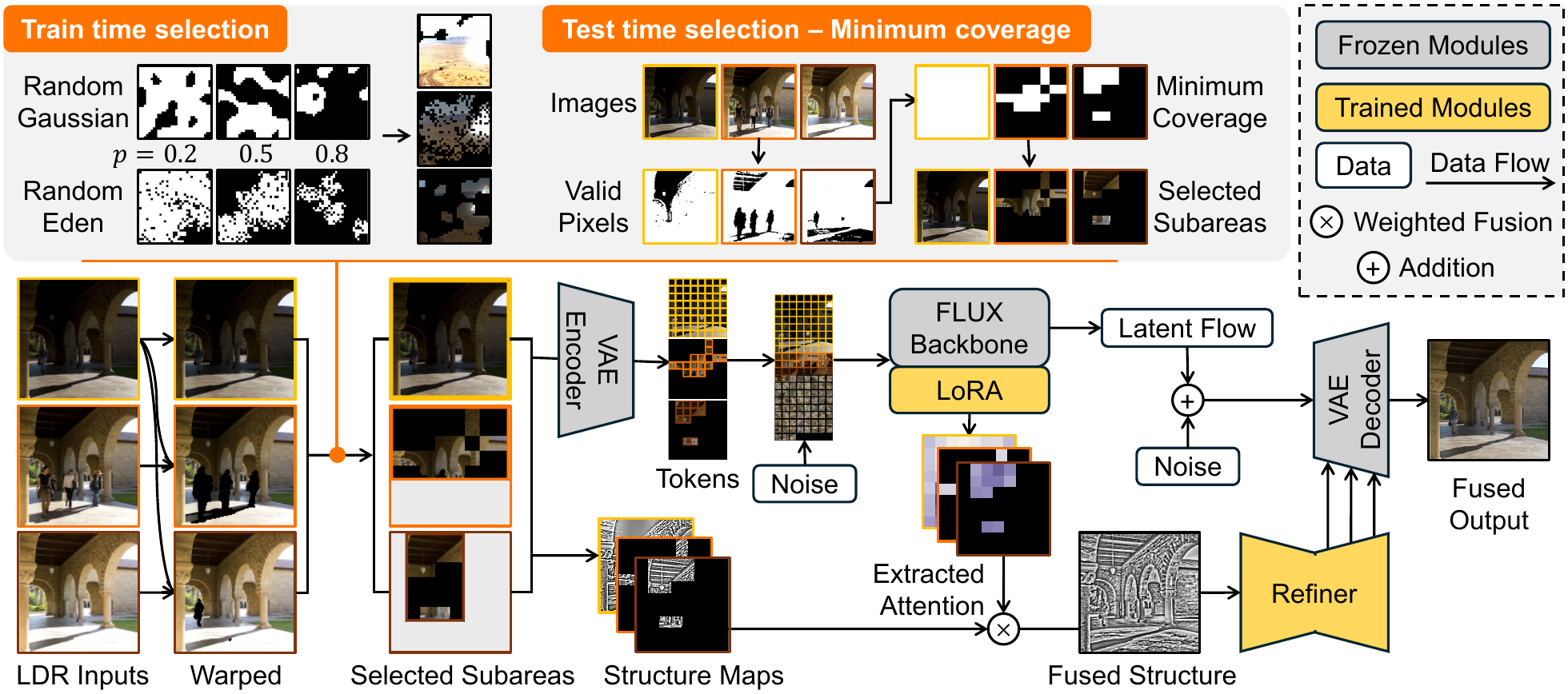}
    \caption{Our pipeline adaptively routes selected image subareas into the generative backbone and extracts backbone attention to guide structure refinement. At train time, subareas are randomly selected to augment training; at test time, a minimum coverage strategy is used to maximize information input. Example is from DeghostingIQA.}
    \label{fig:pipeline}
\end{figure*}

\subsection{One-step generative backbone}

To support an arbitrary number of input images, we adopt a transformer-based model that naturally handles variable-length inputs. Specifically, we use FLUX.2-klein-4B~\citep{flux-2-klein-2026} as our base model. It provides strong image priors and natively supports image generation conditioned on multiple references, making it well suited to our task formulation.

The base model consists of a VAE encoder $\operatorname{Enc}$, a transformer backbone $\mathcal{B}_\theta$, and a VAE decoder $\operatorname{Dec}$. As shown in \cref{fig:pipeline}, given the observations of an MEF problem, reference images are first warped to the anchor frame using a pretrained optical flow model RAFT~\citep{teed2020raft}, and possibly occluded pixels failing the forward-backward warp consistency check are masked black. 
Here we select image subareas (see selection strategy in \cref{sec:token-selector}), discard all unselected pixel values, and fill the corresponding areas with black (see discussion in \appref{app:canvas-fill}).

The subarea observations are then encoded into latents $\{\operatorname{Enc}(O_i)\}_{i=1}^{N}$ and split into tokens, each corresponding to a $16\times16$ patch in the original image. We accelerate encoding with {\it bounding-box cropping}: for each image, we only encode the minimum bounding box that covers all selected subareas. For unselected subareas within the bounding box, we discard the corresponding tokens after encoding. Rotary Position Encoding~\citep{su2024roformer} encodes both the global spatial position of each token and the image to which it belongs. We encode the anchor frame as the first frame, with other observations following. 

We denote $z_{\mathrm{init}}$ as a randomly initialized latent, $z_{\mathrm{gt}} = \operatorname{Enc}(E_k)$ as the latent of the ground truth enhanced image that we would like to approach, and $z_t = t z_{\mathrm{init}} + (1-t)z_{\mathrm{gt}}$ as an intermediate point along the flow path. As a flow-predicting model, the backbone is trained to predict the velocity along the flow path:

\begin{equation}
\begin{split}
&\mathcal{B}_{\theta}\!\left(t, \operatorname{Enc}(O_k), \{\operatorname{Enc}(O_i)\}_{i\ne k}, z_t\right) = z_{\mathrm{init}} - z_{\mathrm{gt}}.
\end{split}
\end{equation}

At inference time, we use a single Euler step for efficient generation:

\begin{equation}
\begin{split}
\hat{z}_{\mathrm{gt}}
&= z_{\mathrm{init}} - \mathcal{B}_{\theta^*}\!\left(1, \operatorname{Enc}(O_k), \{\operatorname{Enc}(O_i)\}_{i\ne k}, z_{\mathrm{init}}\right).
\end{split}
\end{equation}

Here, $\hat{E}_k = \operatorname{Dec}(\hat{z}_{\mathrm{gt}})$ and $\hat{z}_{\mathrm{gt}}$ denote the predicted enhanced image and its latent representation, respectively. Through this end-to-end training process, the model learns to align the generated content with the anchor and produce an image whose exposure and color distribution resemble those of the high-quality enhanced image $E_k$.

We finetune the model backbone using LoRA~(Low-Rank Adaptation~\citep{hu2022lora}) with a latent-space MSE loss, while keeping the VAE encoder and decoder frozen. This preserves the pretrained generative prior and general functionality while adapting the model to exposure fusion.

\subsection{Extracted-attention-guided refiner}

\begin{figure}[t]
  \centering
  \includegraphics[width=\linewidth]{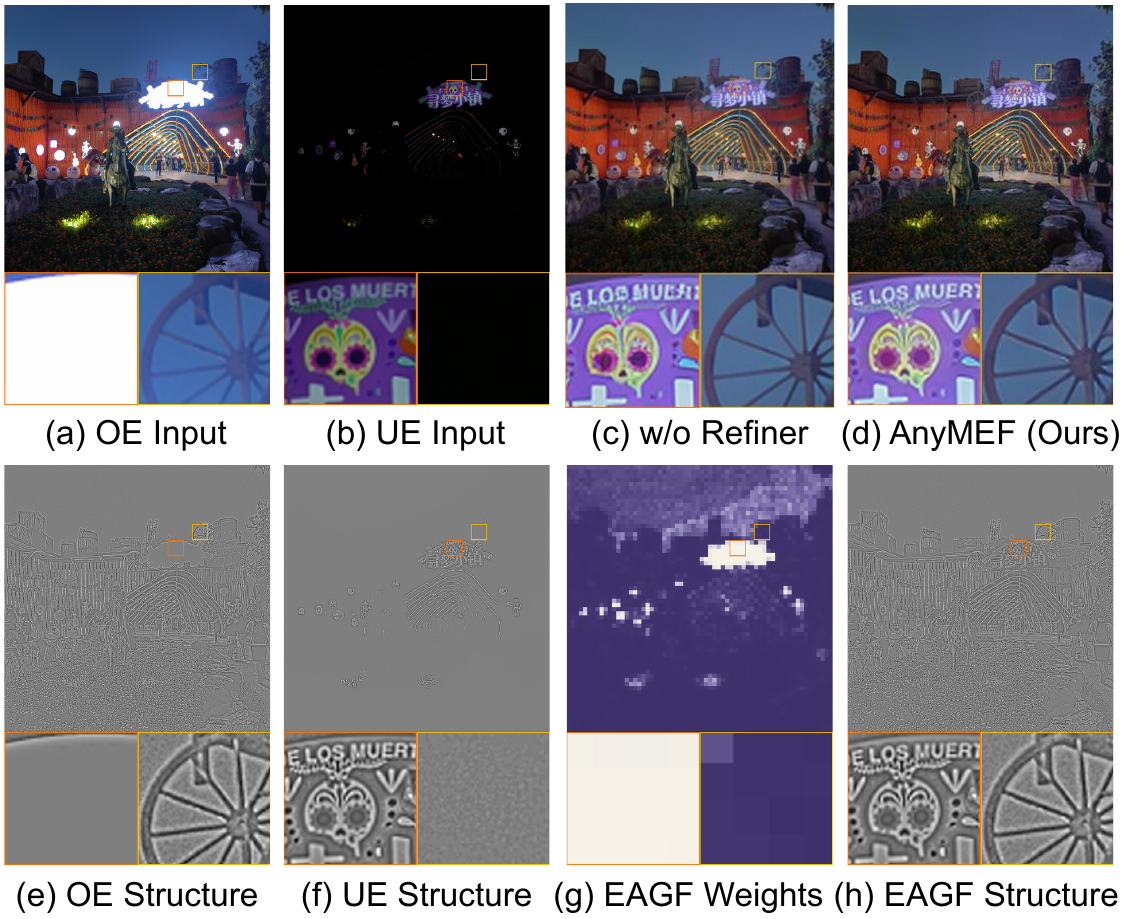}
  \caption{Qualitative example from UltraFusionPlus~\citep{chen2025ultrafusion}, where (a)--(b) are fed as full frames into AnyMEF. Directly decoding from the backbone often loses fine details (c); injecting structure maps (e)--(f) fused with EAGF weights (g) into the refiner restores the text details in (d). In the visualization (g), white and purple indicate higher attention to the UE and OE images, respectively.}
  \label{fig:ablation}
\end{figure}

A key challenge of latent-flow-based generative models for image enhancement is the information bottleneck of the VAE. An RGB patch with $3\times16\times16$ values is encoded into a $128$-dimensional visual token, reducing the representation dimensionality by $83.3\%$. This bottleneck can discard fine details (as shown in \cref{fig:ablation}(c)), motivating us to inject structural information back into the decoding process. However, the $N$ input images contain both useful details and degraded content: selection and fusion require image-quality awareness comparable to that needed for MEF itself.

We observe that the finetuned transformer backbone implicitly provides such quality awareness through its internal attention patterns.
Specifically, in each transformer block $\ell$, the anchor tokens, reference tokens, and current latent tokens iterate after attending to each other. After the final block, the tokens corresponding to the current latent are projected to predict the output flow. As visualized in \cref{fig:ablation}(g), we find that the attention between output positions and other tokens correlates with the quality of the corresponding content, especially in later blocks.

Let $a_{p,i}^{(\ell)}$ denote the attention from output position $p$ to the corresponding token in input image $i$ at block $\ell$, averaged over attention heads. We aggregate the attention from the set of selected late blocks $\mathcal{L}$, normalize it across inputs, and use them to fuse each area of the structure maps $\{S_i\}_{i=1}^{N}$:

\begin{equation}
\begin{gathered}
 a_{p,i}
 =
 \frac{1}{|\mathcal{L}|}
 \sum_{\ell\in\mathcal{L}}a_{p,i}^{(\ell)},
 \qquad
 w_{p,i}
 =
 \frac{a_{p,i}}{\sum_{j=1}^{N}a_{p,j}},\\
 S_{\mathrm{fused}}(p)
 =
 \sum_{i=1}^{N}w_{p,i}S_i(p).
\end{gathered}
 \label{eq:eagf}
\end{equation}
For unselected tokens, $a_{p,i}$ is set to $0$.
The structure map $S_i$ in \cref{eq:eagf} is the locally normalized luminance of the $i$-th input image, following the local luminance normalization in the structural term of SSIM~\citep{wang2004ssim}. Let $\ell_i(p)$ be the luminance at pixel $p$, and let $\mu_i(p)$ and $\sigma_i(p)$ be its local mean and standard deviation computed with an $11\times11$ Gaussian window of $\sigma=1.5$. Then
\begin{equation}
\begin{gathered}
 S_i(p)
 =
 \frac{1}{\tau}
 \operatorname{clip}\left(
 \frac{\ell_i(p)-\mu_i(p)}{\max\left(\sigma_i(p),\sqrt{c_3}\right)},
 -\tau,\tau
 \right),
\end{gathered}
 \label{eq:structure}
\end{equation}
with $c_3 = 4.5\times 10^{-4}$ and $\tau=3$. Subtracting the local mean removes the absolute brightness, and dividing by the local standard deviation removes the local contrast scale, so $S_i$ retains only the edges and textures of input $i$. Note that structure extraction and fusion are only performed over valid pixels from selected image subareas.

The fused structure map $S_{\mathrm{fused}}$ is fed into a structure refiner which mirrors the multi-scale residual architecture of the FLUX.2 VAE encoder. Multi-scale structural features are extracted and injected into corresponding blocks of the VAE decoder through zero-initialized residual adapters.

During refiner training, the FLUX backbone and VAE remain frozen. Since the generative backbone may produce an aesthetically preferred exposure and color distribution that differs from the ground truth, we first apply a robust per-channel mean--standard-deviation matching operation to the ground truth. Denoting the resulting target by $\tilde{E}_k$ and the refined output by $\hat{E}_k^{\mathrm{ref}}$, we optimize the loss $\mathcal{L}_{\mathrm{ref}} = \lVert\hat{E}_k^{\mathrm{ref}}-\tilde{E}_k\rVert_1$. This encourages the refiner to restore structural details without altering the exposure and color distribution determined by the generative backbone.

\subsection{Subarea selection strategies}
\label{sec:token-selector}

The simplest inference strategy, which we refer to as \textit{Dense}, retains all full-frame input images without selection. However, as the number of input images increases, encoding all full-frame images with the VAE and routing all reference tokens into the transformer backbone incurs substantial computational overhead, while redundant or degraded tokens can dilute the attention assigned to well-exposed observations. Hence, we further introduce a minimum coverage (\textit{Min-Cover}) strategy at inference time, which retains the complete anchor image $O_k$ to preserve a seamless spatial structure and selects a minimal subset of $16\times 16$ reference subareas that covers the remaining valid pixels.

Specifically, we define a pixel in image $O_i$ as \textit{valid} if it is not occluded according to the optical-flow consistency check and its 8-bit mean RGB intensity falls within $[5, 250]$. For each $16\times 16$ spatial subarea $s$, let $\mathcal{V}_{i,s} \subseteq s$ denote the set of valid pixels in $O_i$. We first determine the maximum coverable pixel set across all $N$ images, $\mathcal{U}_s = \bigcup_{i=1}^{N} \mathcal{V}_{i,s}$, and then enumerate anchor-containing subsets to find the minimal subset $\mathcal{S}_s^\star$ that achieves the same valid pixel coverage:
\begin{equation}
  \mathcal{S}_s^\star = \argmin_{\substack{\mathcal{S} \subseteq \{1, \dots, N\}, ~k \in \mathcal{S}}} |\mathcal{S}|
  \quad \text{s.t.} \quad
  \bigcup_{i \in \mathcal{S}} \mathcal{V}_{i,s} = \mathcal{U}_s.
  \label{eq:min-cover}
\end{equation}
Here, $\mathcal{S}$ denotes a candidate subset of input image indices including the anchor $k$, and $\bigcup_{i \in \mathcal{S}} \mathcal{V}_{i,s}$ is the set of pixels validly observed by at least one image in $\mathcal{S}$. To break ties deterministically when multiple minimal subsets of equal size achieve $\mathcal{U}_s$, we sort all reference images by their temporal distance $|t_i - t_k|$ to the anchor $O_k$ and prioritize subsets containing earlier-ranked images in lexicographic order, concentrating the selected subareas onto fewer, temporally closer references. Although \cref{eq:min-cover} is a minimum set cover problem that is NP-hard with respect to $N$, the number of candidate images is small in practice ($N \le 10$ in our benchmarks) and the coverage check across each $16\times 16$ subarea can be vectorized via parallel 64-bit bitwise operations. Consequently, the solver overhead is negligible, accounting for less than $0.1\%$ of the total inference time.

\paragraph{Train-time selection.}
While minimum coverage selection aggregates informative observations at inference time, we aim for the trained model to generalize to arbitrary subarea subsets rather than overfitting to a specific selection policy. During training, we therefore adopt a randomized subarea selection strategy that mixes \textit{Gaussian} and \textit{Eden} masks with equal probability. Rather than dropping subareas uniformly at random, both strategies exhibit spatial clustering to mimic realistic selection patterns: as illustrated in the upper-left corner of \cref{fig:pipeline}, Gaussian masks yield smoother, more connected regions, whereas Eden masks produce more fragmented patterns:
\begin{compactitemize}
  \item \textit{Gaussian random mask:} On the $(H/16)\times(W/16)$ subarea grid, we sample i.i.d.\ standard normal noise $Z \sim \mathcal{N}(0, 1)$, smooth it with a 2D Gaussian filter $G_\sigma$ of random scale $\sigma$, and select the top-$(1-p)$ fraction of subareas:
  \begin{equation}
    M_{\mathrm{Gauss}} = \mathbb{I}\!\left(G_\sigma * Z \ge \operatorname{Quantile}_{p}(G_\sigma * Z)\right).
  \end{equation}
  \item \textit{Eden random mask:} Following the Eden cluster growth model~\citep{eden1961two}, we initialize $M^{(0)}$ with $m$ uniformly sampled seed subareas and iteratively add a uniformly chosen 8-connected boundary subarea $\partial M^{(t)}$ until the target retention ratio $1-p$ is reached:
  \begin{equation}
    M^{(t+1)} = M^{(t)} \cup \{s_t\}, \quad s_t \sim \mathcal{U}\!\left(\partial M^{(t)}\right).
  \end{equation}
\end{compactitemize}

For each training image, we independently sample a subarea drop probability $p \sim \mathcal{U}(0, 0.8)$. When $p=0$, the input reduces to the complete image without dropping any subareas; when $p=0.8$, only $20\%$ of the subareas are retained.
Experiments show that this randomized training strategy enables strong generalization across diverse selection policies at test time. Conversely, directly applying minimum coverage selection during training prevents the model from seeing degraded subareas, making it less robust when input quality varies.

\section{Experiments}

\begin{table*}[t]
  \centering
  \caption{Quantitative results and computation costs on DeghostingIQA, DeepHDRVideo, and RealHDRV. Best results in each protocol are highlighted in \bestlegend{green}. Reported TFLOPs and latency exclude optical-flow alignment: MEFLUT, HSDS-MEF, TC-MoA, UltraFusion, and AnyMEF require additional RAFT warping, which costs $4.59$ / $32.13\text{ TFLOPs}$ and ${\sim}340$ / $2392\text{ ms}$ for 2-OE / N-OE.}
  \label{tab:main_comparison}
  \footnotesize
  \setlength{\tabcolsep}{4.0pt}
  \fitwidth{%
  \begin{tabular}{llcccccccccc}
    \toprule
    \multicolumn{2}{c}{\multirow{2}{*}{Method/Protocol}}
      & \multicolumn{2}{c}{DeghostingIQA (3--10)}
      & \multicolumn{3}{c}{DeepHDRVideo (5 images)}
      & \multicolumn{5}{c}{RealHDRV (8 images)} \\
    \cmidrule(lr){3-4}\cmidrule(lr){5-7}\cmidrule(lr){8-12}
    & & MUSIQ & HyperIQA
      & $\mathrm{TMQI}_{S}$ & MUSIQ & HyperIQA
      & $\mathrm{TMQI}_{S}$ & MUSIQ & HyperIQA & TFLOPs & Latency (ms) \\
    \midrule
    MEFLUT~\citep{jiang2023meflut}          & 2-OE & 67.77 & 0.5782 & 0.7263 & 57.54 & 0.4529 & 0.8052 & 63.94 & 0.5353 & \best{0.00003} & \best{1.52} \\
    HSDS-MEF~\citep{wu2025hsdsmef}          & 2-OE & 68.14 & 0.5680 & 0.7032 & 56.00 & 0.4340 & 0.8080 & 63.64 & 0.5154 & 1.79 & 108.27 \\
    TC-MoA~\citep{zhu2024tcmoa}             & 2-OE & 68.53 & 0.5697 & 0.7188 & 55.55 & 0.4497 & 0.8237 & 63.56 & 0.5311 & 39.02 & 2110.06 \\
    FreeMEF~\citep{qu2026freemef}           & 2-OE & 66.42 & 0.4887 & 0.7096 & 54.45 & 0.4143 & 0.8293 & 64.57 & 0.5250 & 1.27 & 252.44 \\
    UltraFusion~\citep{chen2025ultrafusion} & 2-OE & 69.98 & 0.5904 & 0.7193 & 57.92 & 0.4671 & 0.8377 & 66.65 & 0.5726 & 562.01 & 36988.32 \\
    AnyMEF (Dense)                          & 2-OE & \best{75.20} & \best{0.6986} & \best{0.7542} & \best{71.84} & \best{0.6571} & \best{0.8435} & \best{73.34} & \best{0.7001} & 115.37 & 1786.53 \\
    \midrule
    FreeMEF~\citep{qu2026freemef}           & N-OE & 65.80 & 0.5021 & 0.7176 & 57.34 & 0.4334 & 0.8327 & 66.21 & 0.5377 & \best{2.06} & \best{436.57} \\
    AnyMEF (Dense)                          & N-OE & 74.38 & 0.6862 & 0.7477 & 68.81 & 0.6338 & 0.8284 & 71.65 & 0.6718 & 291.47 & 7726.05 \\
    AnyMEF (Min-Cover)                      & N-OE & \best{75.61} & \best{0.7093} & \best{0.7570} & \best{74.25} & \best{0.6791} & \best{0.8418} & \best{74.56} & \best{0.7153} & 94.84 & 1658.00 \\
    \bottomrule
  \end{tabular}%
  }
\end{table*}

\begin{figure*}[t]
  \centering
  \includegraphics[width=\textwidth]{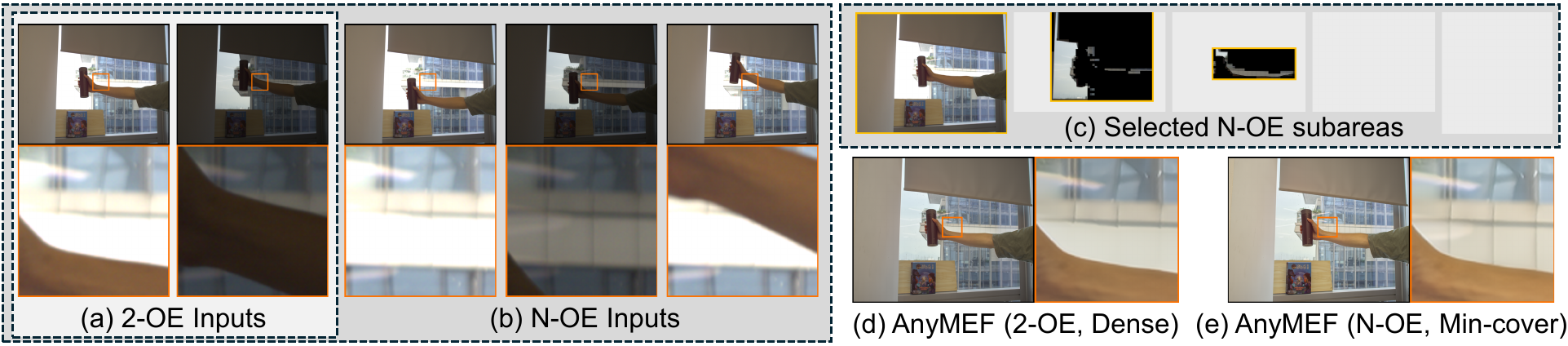}
  \caption{Qualitative results on DeepHDRVideo. In the 2-OE inputs, the vertical wall seams in the background are overexposed in the OE image and occluded in the UE image. The N-OE protocol provides more information and allows AnyMEF to restore the seam accordingly.}
  \label{fig:deephdrv-results}
\end{figure*}

\begin{figure*}[t]
  \centering
  \includegraphics[width=\textwidth]{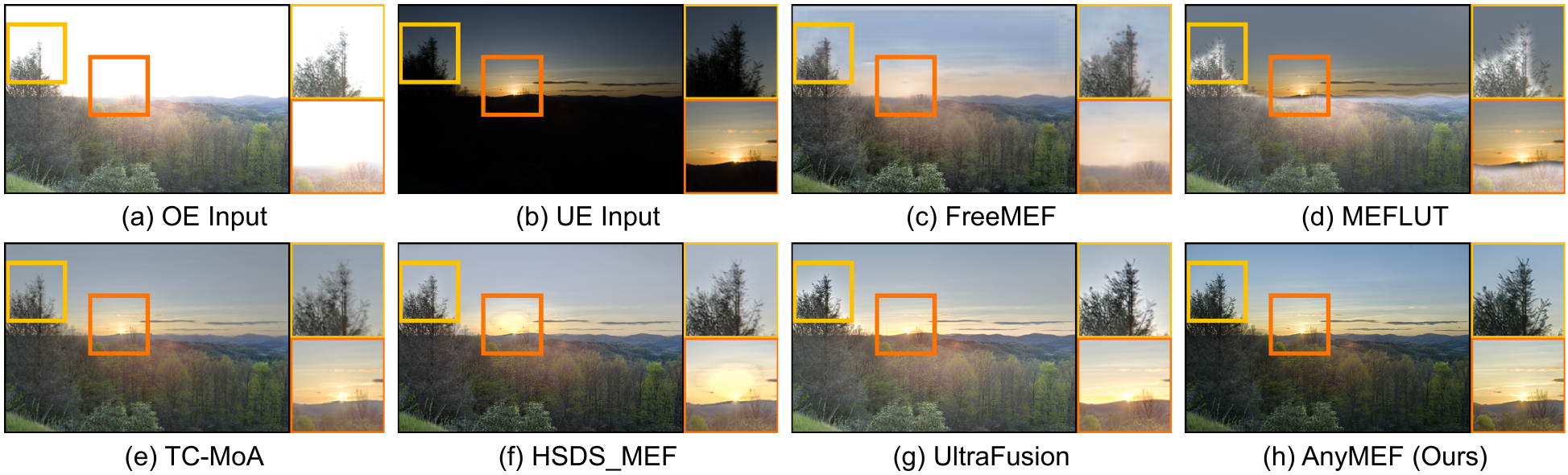}
  \caption{Qualitative results on the MEFB benchmark.}
  \label{fig:mefb-results}
\end{figure*}

\subsection{Training details}

We train our models with data synthesized from a subset of the Unsplash-Lite~\citep{unsplash2026lite} dataset, which consists of 10,662 high-quality images. 

\paragraph{Stage 1: Backbone training.} We initialize the backbone from the pretrained FLUX.2-klein-4B model and fine-tune it with low-rank adaptation (LoRA) of rank 16. The model is trained for 30{,}000 optimization steps on $512\times512$ crops. We use AdamW with a constant learning rate $1\times10^{-5}$ and weight decay $1\times10^{-4}$.

\paragraph{Stage 2: Refiner training.} We freeze the pretrained FLUX backbone and its autoencoder, and extract attention maps from the last 2 backbone transformer blocks for structure map fusion. The refiner, which extracts structure features and injects them into the decoder, is trained for 30{,}000 steps using AdamW with weight decay $1\times10^{-4}$ and a cosine learning rate schedule from $2\times10^{-4}$ to $1\times10^{-6}$.

\subsection{Evaluation protocols}

\paragraph{Datasets.} To comprehensively evaluate the performance of methods, we conduct experiments on 5 MEF datasets: MEFB~\citep{zhang2021mefb} and UltraFusionPlus~\citep{chen2025ultrafusion}, with 2 images per sample; DeepHDRVideo~\citep{chen2021deephdrvideo}, with 5; RealHDRV~\citep{shu2024realhdrv}, with 8; and DeghostingIQA~\citep{fang2020deghostingiqa}, with 3--10 images per sample. DeepHDRVideo and RealHDRV provide ground truth HDR images, while the others do not.

\paragraph{Protocols.} To ensure fair comparison between methods, we design 3 evaluation protocols:
\begin{compactitemize}
    \item 2-OE: Models are provided with 2 images: one overexposed and one underexposed. The OE image is set to be the anchor frame.
    It is used to fairly compare against existing models designed for OE+UE protocols.
    \item 2-UE: Each sample provides the same (OE, UE) pair as in the 2-OE protocol, but the anchor is set to be the UE frame.
    \item N-OE: Models are provided with as many images as available --- 5, 8 and 3--10 for DeepHDRVideo, RealHDRV and DeghostingIQA respectively. The anchor frame is set to be the same OE image as in the 2-OE protocol.
\end{compactitemize}

\paragraph{Metrics.} We use the no-reference metrics MUSIQ~\citep{ke2021musiq} and HyperIQA~\citep{su2020hyperiqa} to assess the aesthetic quality of results. For datasets with ground truth images, we additionally report $\mathrm{TMQI}_{S}$, the structural fidelity component of TMQI~\citep{yeganeh2013tmqi}. We use $\mathrm{TMQI}_{S}$ rather than the full TMQI, which also includes a no-reference statistical naturalness term, to reduce redundancy with the no-reference metrics. We prefer $\mathrm{TMQI}_{S}$ to PSNR and SSIM since the latter two are sensitive to task-ambiguous brightness and contrast, as discussed in \appref{app:metric-choice}.

For external baselines that do not consider inter-frame misalignment (MEFLUT, HSDS-MEF, and TC-MoA), we feed the same RAFT-aligned reference images used by AnyMEF to ensure a fair comparison. More evaluation protocol details can be found in \appref{app:eval-protocol-details}.

\begin{table}[t]
  \centering
  \caption{Quantitative results on MEFB and UltraFusionPlus. Higher is better for all metrics and best results in each protocol are highlighted in \bestlegend{green}.}
  \label{tab:anchor_robustness}
  \footnotesize
  \setlength{\tabcolsep}{3.0pt}
  \fitwidth{%
  \begin{tabular}{llcccc}
    \toprule
    \multicolumn{2}{c}{\multirow{2}{*}{Method/Protocol}}
      & \multicolumn{2}{c}{MEFB (2 images)}
      & \multicolumn{2}{c}{UltraFusionPlus (2)} \\
    \cmidrule(lr){3-4}\cmidrule(lr){5-6}
    & & MUSIQ & HyperIQA & MUSIQ & HyperIQA \\
    \midrule
    MEFLUT~\citep{jiang2023meflut}          & 2-OE & 66.82 & 0.6241 & 67.56 & 0.6047 \\
    HSDS-MEF~\citep{wu2025hsdsmef}          & 2-OE & 66.84 & 0.6031 & 67.45 & 0.5871 \\
    TC-MoA~\citep{zhu2024tcmoa}             & 2-OE & 65.28 & 0.5643 & 68.65 & 0.5997 \\
    FreeMEF~\citep{qu2026freemef}           & 2-OE & 63.28 & 0.5209 & 66.64 & 0.5390 \\
    UltraFusion~\citep{chen2025ultrafusion} & 2-OE & 68.89 & 0.6486 & 70.29 & 0.6326 \\
    AnyMEF (Dense)                          & 2-OE & \best{72.52} & \best{0.7200} & \best{73.70} & \best{0.6966} \\
    \midrule
    FreeMEF~\citep{qu2026freemef}           & 2-UE & 60.18 & 0.5133 & 54.87 & 0.4798 \\
    UltraFusion~\citep{chen2025ultrafusion} & 2-UE & 61.12 & 0.5753 & 54.82 & 0.5159 \\
    AnyMEF (Dense)                          & 2-UE & \best{72.52} & \best{0.7200} & \best{73.17} & \best{0.6824} \\
    \bottomrule
  \end{tabular}%
  }
\end{table}

\begin{table}[t]
  \centering
  \caption{Ablation results under the 2-OE (Dense) and N-OE (Min-Cover) protocols. Higher is better for all metrics, with best in each group highlighted in \bestlegend{green}.}
  \label{tab:ablation}
  \footnotesize
  \setlength{\tabcolsep}{3.5pt}
  \fitwidth{%
  \begin{tabular}{llcccc}
    \toprule
    \multicolumn{2}{c}{\multirow{2}{*}{Variant/Protocol}}
      & \multicolumn{2}{c}{RealHDRV}
      & \multicolumn{2}{c}{DeepHDRVideo} \\
    \cmidrule(lr){3-4}\cmidrule(lr){5-6}
    & & $\mathrm{TMQI}_{S}$ & HyperIQA
      & $\mathrm{TMQI}_{S}$ & HyperIQA \\
    \midrule
    AnyMEF (Dense)                & 2-OE & \best{0.8435} & \best{0.7001} & \best{0.7542} & \best{0.6571} \\
    \quad w/o Synthetic Signs     & 2-OE & 0.8344 & 0.6910 & 0.7370 & 0.6428 \\
    \quad w/o Refiner             & 2-OE & 0.8215 & 0.6704 & 0.7180 & 0.6475 \\
    \quad w/o Extracted Attention & 2-OE & 0.8412 & 0.6961 & 0.7500 & 0.6565 \\
    \midrule
    AnyMEF (Min-Cover)            & N-OE & \best{0.8418} & 0.7153 & \best{0.7570} & 0.6791 \\
    \quad w/o Anchor Retention    & N-OE & 0.8230 & \best{0.7163} & 0.7402 & \best{0.6821} \\
    \quad Train w/ Min-Cover      & N-OE & 0.8412 & 0.7104 & 0.7561 & 0.6599 \\
    \bottomrule
  \end{tabular}%
  }
\end{table}

\begin{table}[t]
  \centering
  \caption{Computational breakdown on N-OE RealHDRV. ``Total TFLOPs'' sums the computation of the VAE Encoder, Backbone, VAE Decoder ($19.39\text{ T}$), Refiner ($8.99\text{ T}$), and 7-pair RAFT alignment ($32.13\text{ T}$). Relative changes are reported with respect to Dense.}
  \label{tab:computation-cost}
  \footnotesize
  \setlength{\tabcolsep}{3.0pt}
  \fitwidth{%
  \begin{tabular}{lccc}
    \toprule
    \multirow{2}{*}{Metric} & \multirow{2}{*}{Dense} & \multicolumn{2}{c}{Sparse (Min-Cover)} \\
    \cmidrule(lr){3-4}
    & & w/o BBox-VAE & w/ BBox-VAE \\
    \midrule
    Encoder TFLOPs $\downarrow$  & 34.17 & 34.17 ($-0.0\%$) & 8.84 ($-74.1\%$) \\
    Image Tokens $\downarrow$    & 32{,}256 & 4{,}714 ($-85.4\%$) & 4{,}714 ($-85.4\%$) \\
    Backbone TFLOPs $\downarrow$ & 228.91 & 57.61 ($-74.8\%$) & 57.61 ($-74.8\%$) \\
    Total TFLOPs $\downarrow$    & 323.60 & 152.31 ($-52.9\%$) & 126.97 ($-60.8\%$) \\
    \midrule
    $\mathrm{TMQI}_{S}$ $\uparrow$ & 0.8284 & \best{0.8420} & 0.8418 \\
    HyperIQA $\uparrow$          & 0.6718 & 0.7144 & \best{0.7153} \\
    \bottomrule
  \end{tabular}%
  }
\end{table}

\subsection{Results}

\paragraph{2-OE Comparison.} We first perform a fair comparison among all methods on the 2-OE protocol, which is the protocol most existing methods were trained to be specialized for. Quantitative results can be seen in the 2-OE rows in \cref{tab:main_comparison} and \cref{tab:anchor_robustness}, showing that the performance of AnyMEF significantly exceeds other methods by a large margin. Qualitative results in \cref{fig:mefb-results} and \cref{app:qualitative} show that AnyMEF produces fewer halo artifacts and restores fine details more accurately in overexposed regions.

\paragraph{Multi-input comparison.} We further test AnyMEF and FreeMEF on N-OE, which allows models to utilize additional input images, such as in \cref{fig:deephdrv-results} where details are missing in both 2-OE images. As shown in \cref{tab:main_comparison}, minimum coverage selection enables AnyMEF (Min-Cover) under N-OE to effectively filter out redundant observations and outperform both 2-OE and N-OE dense full-frame fusion while requiring even less computation than 2-OE Dense.

\paragraph{Robustness to anchor selection.}
FreeMEF and UltraFusion use anchor-specific processing, so we swap their OE and UE inputs to evaluate the 2-UE protocol, where the UE image serves as the anchor. As shown in \cref{tab:anchor_robustness}, both methods suffer a substantial performance drop due to this protocol mismatch, whereas AnyMEF remains stable when switching the anchor from OE to UE.

\paragraph{Computation cost.}
\cref{tab:main_comparison} reports inference computation costs on RealHDRV, profiled on a single NVIDIA H20-3e GPU. Although AnyMEF is built on a large generative backbone, AnyMEF requires only 21\% as many TFLOPs and 5\% as much inference time as the diffusion-based UltraFusion under 2-OE. Under the 8-image N-OE protocol (\cref{tab:computation-cost}), minimum coverage selection prunes 85.4\% of image tokens and cuts backbone FLOPs by 74.8\%, while bounding-box VAE cropping (BBox-VAE) further reduces VAE encoding FLOPs by 74.1\% without affecting fusion quality.

\subsection{Ablation studies}

\cref{tab:ablation} evaluates our data synthesis, architectural components, and subarea selection strategies on RealHDRV and DeepHDRVideo.

\paragraph{Synthetic signs.} Removing synthetic illuminated signs during training (\textit{w/o Synthetic Signs}) degrades both structural fidelity and perceptual quality, as the model lacks supervision for locally non-monotonic tone mapping on bright emissive regions.

\paragraph{Refiner.} Without the structure refiner (\textit{w/o Refiner}), the information bottleneck of VAE downsampling leads to a sharp decline in structural fidelity and distorted fine details, which is especially observable in areas with small text: as shown in \cref{fig:ablation}(c), the text ``LOS MEUR'' is distorted in the directly decoded output of the backbone, and restored by the refiner in \cref{fig:ablation}(d).

\paragraph{Extracted attention.} Controlled degradation experiments in \appref{app:attention-quality} verify that the extracted backbone attention dynamically responds to local reference quality, monotonically discounting blurred, noisy, or clipped regions. To evaluate its end-to-end impact, we retrain a refiner in which EAGF is substituted by uniform averaging across exposures (\textit{w/o Extracted Attention}). The resulting drop in both metrics confirms that the quality-aware weights for structure fusion are beneficial to the final output quality.

\paragraph{Anchor retention.} Under minimum coverage inference, allowing anchor subareas to be dropped instead of retaining the complete anchor image (\textit{w/o Anchor Retention}) causes a notable drop in structural fidelity, confirming that keeping the complete anchor grid is essential for preserving spatial structure and preventing boundary seams across exposures.

\paragraph{Train-time random selection.} Replacing our randomized Gaussian/Eden subarea dropout with deterministic minimum coverage selection during training (\textit{Train w/ Min-Cover}) causes performance degradation despite matching the test-time selection policy. We conjecture that this is because the random selection policy exposes the model to a richer variety of training inputs spanning both high- and low-quality subareas, making it more robust to inputs of varying quality.
\section{Conclusion}

In this work, we formulate multi-exposure fusion as an observation-guided enhancement task. Building on a pretrained transformer-based generative model, we propose AnyMEF, a unified model that flexibly handles diverse MEF protocols while exploiting generative priors. Despite being fine-tuned solely on synthetic data, AnyMEF significantly outperforms existing methods across multiple benchmarks, achieving both high fidelity and computational efficiency. We discuss limitations, including computational cost, potential color biases, and the restriction of our experiments to FLUX, in \appref{app:limitations}.

{
    \small
    \bibliographystyle{ieeenat_fullname}
    \bibliography{main}
}

\clearpage

\maketitlesupplementary

\appendix
\counterwithin{figure}{section}
\counterwithin{table}{section}

\renewcommand{\topfraction}{0.95}
\renewcommand{\bottomfraction}{0.8}
\renewcommand{\textfraction}{0.05}
\renewcommand{\floatpagefraction}{0.7}
\renewcommand{\dbltopfraction}{0.95}
\renewcommand{\dblfloatpagefraction}{0.7}
\setcounter{topnumber}{4}
\setcounter{bottomnumber}{3}
\setcounter{totalnumber}{6}
\setcounter{dbltopnumber}{4}

\section{Limitations}
\label{app:limitations}
\paragraph{Computation efficiency.} Compared with lightweight CNN-based methods, the heavy computation load of AnyMEF, despite being lower than that of UltraFusion, is a critical issue for practical applications. This is a common challenge faced by current generative-model-based image enhancement methods: in practical applications, they can typically only be used for cloud processing after image capture, rather than for real-time enhancement on mobile devices.
\paragraph{Color biases.} Since we also include color grading within the scope of optimization, the color grading of the final output image may deviate visually to some extent. Future work will try to make it more controllable.
\paragraph{Beyond FLUX.} In this work, our experiments are conducted only with FLUX.2-klein-4B~\citep{flux-2-klein-2026} as the base model. We choose it because it has a relatively small number of parameters, strong performance, and is open-source. In fact, our adaptation method should also be applicable to various existing or future transformer-based generative models with multi-reference capabilities, which remains to be further explored.

\section{More qualitative results}
\label{app:qualitative}
\begin{figure*}[p]
  \centering
  \includegraphics[width=0.98\textwidth]{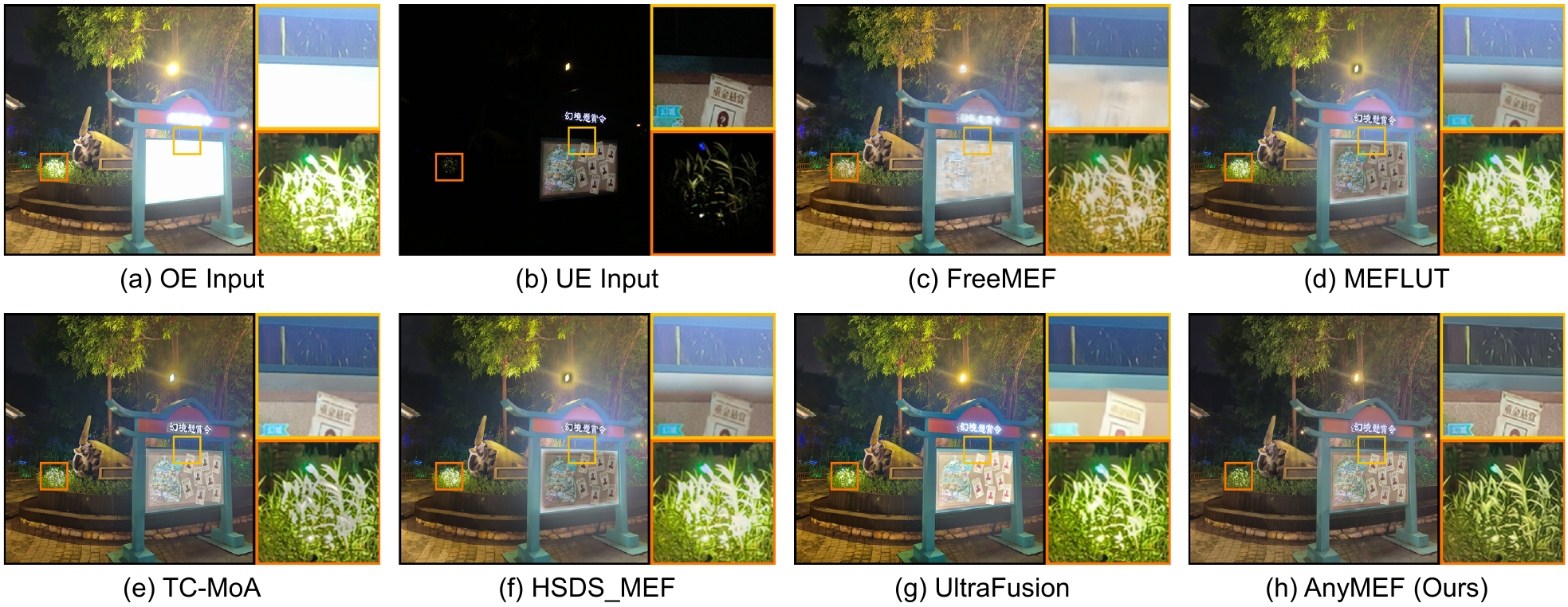}
  \caption{Qualitative results on UltraFusionPlus~\citep{chen2025ultrafusion}.}
  \label{fig:appendix-ufb}
  \vspace{0.5em}
  \includegraphics[width=0.98\textwidth]{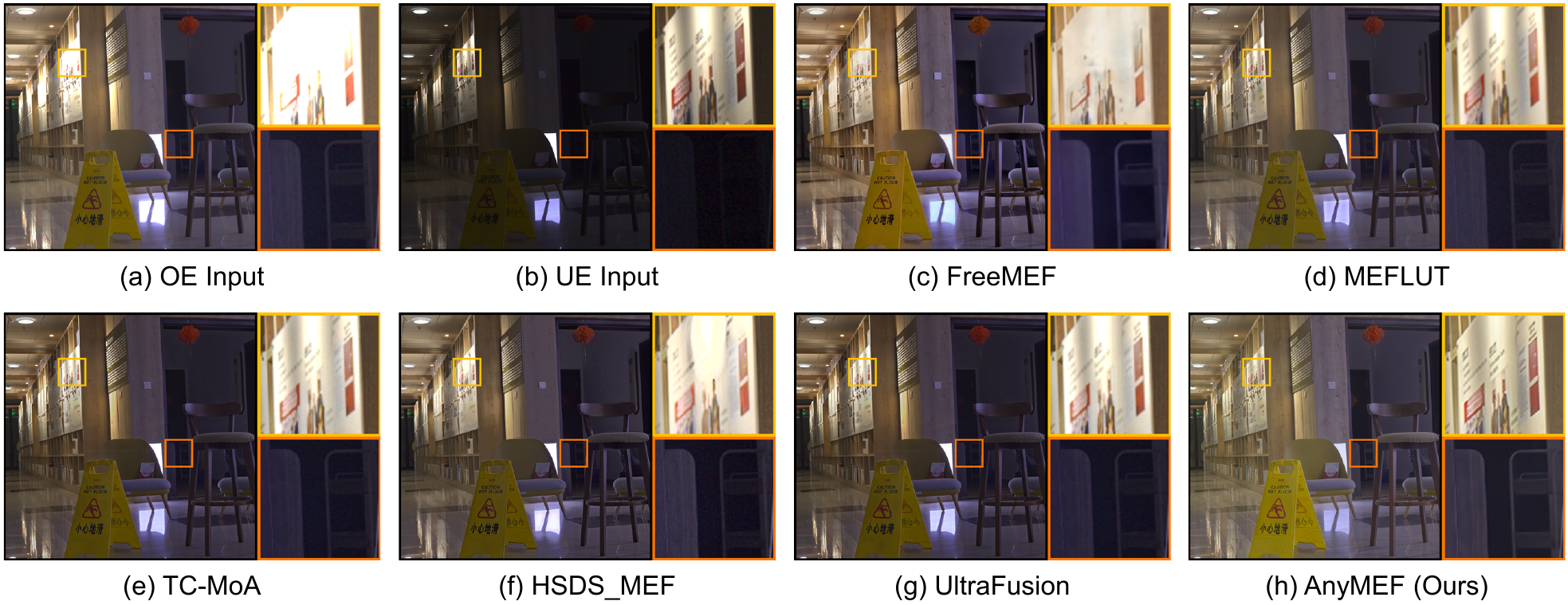}
  \caption{Qualitative results on RealHDRV~\citep{shu2024realhdrv}.}
  \label{fig:appendix-realhdrv}
  \vspace{0.5em}
  \includegraphics[width=0.98\textwidth]{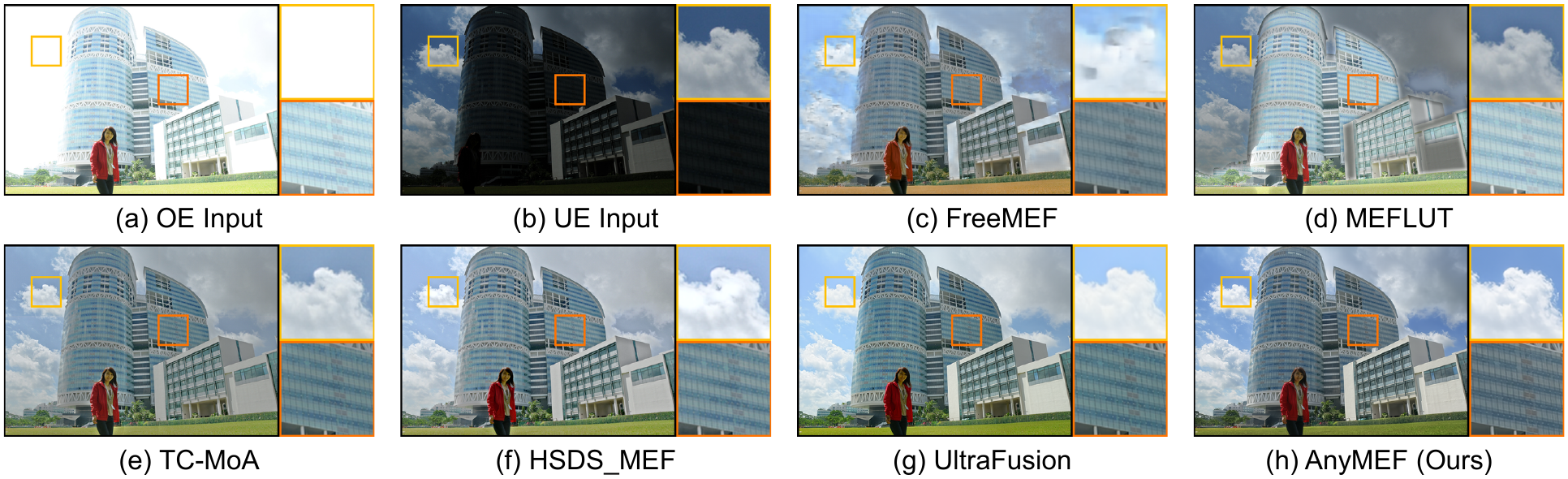}
  \caption{Qualitative results on DeghostingIQA~\citep{fang2020deghostingiqa}.}
  \label{fig:appendix-deghostingiqa}
\end{figure*}

More qualitative results can be seen in \cref{fig:appendix-ufb}, \cref{fig:appendix-realhdrv} and \cref{fig:appendix-deghostingiqa}.

\section{Evaluation protocol details}
\label{app:eval-protocol-details}

We define deterministic rules for each dataset to determine which images are selected as inputs under the 2-OE, 2-UE, and N-OE protocols.

\paragraph{MEFB \& UltraFusionPlus.} Each sample in these two datasets provides one overexposed image and one underexposed image. We use both images as inputs under all three protocols.

\paragraph{RealHDRV.} Each RealHDRV sample provides HDR ground truth at eight time instants, together with one overexposed and one underexposed LDR image at each instant. We denote these images by $I_{t,\mathrm{HDR}}$, $I_{t,\mathrm{OE}}$, and $I_{t,\mathrm{UE}}$, where $t\in\{1,2,\ldots,8\}$. In the 2-OE protocol, the input set is $\{I_{4,\mathrm{OE}}, I_{5,\mathrm{UE}}\}$, with $I_{4,\mathrm{OE}}$ as the anchor and $I_{4,\mathrm{HDR}}$ as the ground truth. In the N-OE protocol, the input set is $\{I_{1,\mathrm{UE}}, I_{2,\mathrm{OE}}, I_{3,\mathrm{UE}}, I_{4,\mathrm{OE}}, I_{5,\mathrm{UE}}, I_{6,\mathrm{OE}}, I_{7,\mathrm{UE}}, I_{8,\mathrm{OE}}\}$, with $I_{4,\mathrm{OE}}$ as the anchor and $I_{4,\mathrm{HDR}}$ as the ground truth. In the 2-UE protocol, the input set is $\{I_{5,\mathrm{UE}}, I_{4,\mathrm{OE}}\}$, with $I_{5,\mathrm{UE}}$ as the anchor and $I_{5,\mathrm{HDR}}$ as the ground truth. 

\paragraph{DeepHDRVideo.} Each DeepHDRVideo sample provides five alternating-exposure LDR images and an HDR ground truth corresponding to the center time instant. It contains two types of samples: ``high'' samples, which provide $\{I_{1,\mathrm{OE}},\ab I_{2,\mathrm{UE}},\ab I_{3,\mathrm{OE}},\ab I_{4,\mathrm{UE}},\ab I_{5,\mathrm{OE}},\ab I_{3,\mathrm{HDR}}\}$, and ``low'' samples, which provide $\{I_{1,\mathrm{UE}},\ab I_{2,\mathrm{OE}},\ab I_{3,\mathrm{UE}},\ab I_{4,\mathrm{OE}},\ab I_{5,\mathrm{UE}},\ab I_{3,\mathrm{HDR}}\}$. In the N-OE and 2-OE protocols, we use only the high samples, with $I_{3,\mathrm{OE}}$ as the anchor and $I_{3,\mathrm{HDR}}$ as the ground truth. The input set for N-OE is $\{I_{1,\mathrm{OE}}, I_{2,\mathrm{UE}}, I_{3,\mathrm{OE}}, I_{4,\mathrm{UE}}, I_{5,\mathrm{OE}}\}$, while that for 2-OE is $\{I_{3,\mathrm{OE}}, I_{4,\mathrm{UE}}\}$. The 2-UE protocol uses only the low samples, with input set $\{I_{3,\mathrm{UE}}, I_{4,\mathrm{OE}}\}$, $I_{3,\mathrm{UE}}$ as the anchor, and $I_{3,\mathrm{HDR}}$ as the ground truth. 

\paragraph{DeghostingIQA.} We rank the valid images in each scene by the provided exposure values when available, and otherwise by their mean luminance. The brightest image is used as the anchor and the darkest image as the reference in 2-OE; the two are swapped in 2-UE. In the N-OE protocol, the brightest image remains the anchor and all remaining images are used as references.

For testing convenience, we resize all test images and their corresponding ground truth images so that neither dimension exceeds 1024 pixels. Specifically, for images whose longer side is no greater than 1024, we test them at their original resolution; for images whose longer side exceeds 1024 while their shorter side is no greater than 1024, we crop the central 1024 pixels along the longer side; for images whose shorter side also exceeds 1024, we first resize them so that the shorter side has length 1024 and then crop the central 1024 pixels along the longer side.

\section{Choice of metrics}
\label{app:metric-choice}

Because the input of MEF is uncalibrated and the output is a display-ready image, which tone mapping---in brightness, contrast and color---a correct output should adopt is ambiguous: several LDR images are consistent with the same scene content. A reference-based metric for MEF should therefore be

\begin{figure*}[t]
  \centering
  \includegraphics[width=\textwidth]{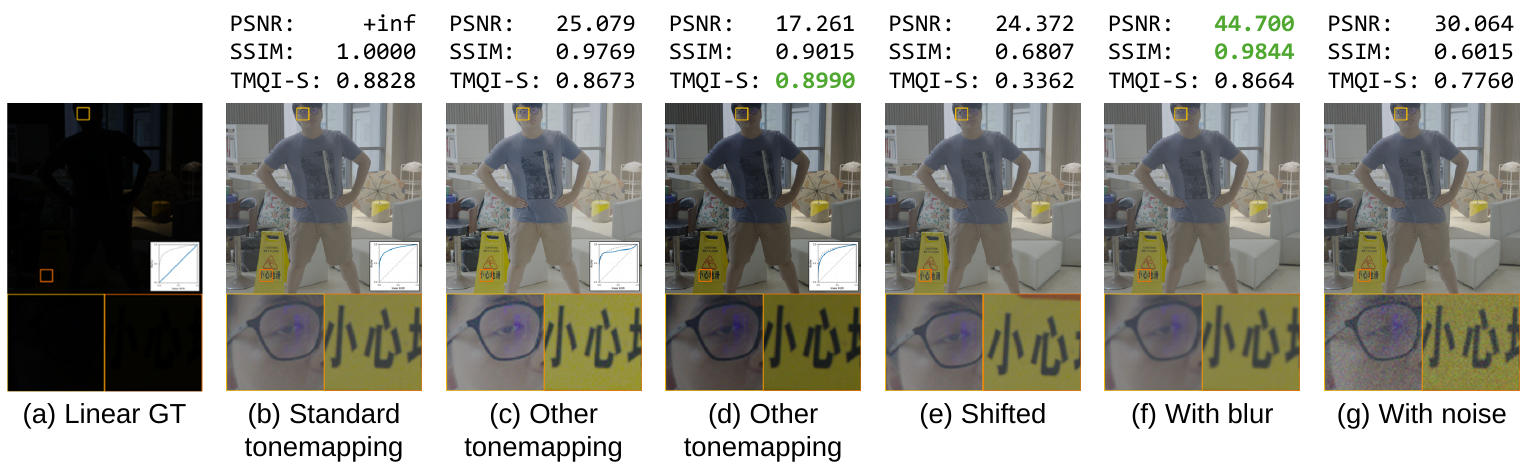}
  \caption{Why PSNR and SSIM are not suitable reference metrics for MEF (RealHDRV). (a) The linear HDR ground truth. (b) The standard tone mapping, which is also the reference for PSNR and SSIM. (c), (d) Two other tone mappings of the same linear HDR image, which we regard as valid MEF outputs. (e)--(g) The image in (b) degraded with a small translation, a slight blur and Gaussian noise, respectively.}
  \label{fig:metric-demo}
  \vspace{0.8em}
  \captionsetup{type=table}
  \captionof{table}{PSNR, SSIM and $\mathrm{TMQI}_S$ on RealHDRV and DeepHDRVideo under the 2-OE, 2-UE, and N-OE protocols. PSNR and SSIM are computed between the output and a fixed $\mu$-law tone mapping of the HDR ground truth, $T(H)=\mathrm{clip}\!\left(\log(1+5000H)/\log(5001),0,1\right)$. $\mathrm{TMQI}_S$ is computed against the unmodified linear HDR ground truth. Higher is better for all metrics, with the best result in each protocol highlighted in \bestlegend{green}.}
  \label{tab:psnr-ssim}
  \footnotesize
  \setlength{\tabcolsep}{4.5pt}
  \begin{tabular}{llcccccc}
    \toprule
    \multicolumn{2}{c}{\multirow{2}{*}{Method/Protocol}} & \multicolumn{3}{c}{RealHDRV} & \multicolumn{3}{c}{DeepHDRVideo} \\
    \cmidrule(lr){3-5}\cmidrule(lr){6-8}
     & & PSNR (dB) & SSIM & $\mathrm{TMQI}_S$ & PSNR (dB) & SSIM & $\mathrm{TMQI}_S$ \\
    \midrule
    MEFLUT~\citep{jiang2023meflut}          & 2-OE & 16.87 & 0.8516 & 0.8052 & 17.39 & 0.8736 & 0.7263 \\
    HSDS-MEF~\citep{wu2025hsdsmef}          & 2-OE & 16.72 & 0.8011 & 0.8080 & 16.83 & 0.8074 & 0.7032 \\
    TC-MoA~\citep{zhu2024tcmoa}             & 2-OE & 14.89 & 0.7867 & 0.8237 & 15.28 & 0.7936 & 0.7188 \\
    FreeMEF~\citep{qu2026freemef}           & 2-OE & 16.45 & 0.8021 & 0.8293 & 18.10 & 0.8250 & 0.7096 \\
    UltraFusion~\citep{chen2025ultrafusion} & 2-OE & 17.88 & \best{0.8653} & 0.8377 & 18.54 & \best{0.8878} & 0.7193 \\
    AnyMEF (Dense)                          & 2-OE & \best{19.70} & 0.8627 & \best{0.8435} & \best{21.40} & 0.8640 & \best{0.7542} \\
    \midrule
    FreeMEF~\citep{qu2026freemef}           & 2-UE & 11.26 & 0.6128 & 0.8106 & 12.42 & 0.6330 & 0.7136 \\
    UltraFusion~\citep{chen2025ultrafusion} & 2-UE & 11.47 & 0.6891 & 0.7905 & 11.93 & 0.7023 & 0.6837 \\
    AnyMEF (Dense)                          & 2-UE & \best{19.26} & \best{0.8553} & \best{0.8298} & \best{20.87} & \best{0.8552} & \best{0.7421} \\
    \midrule
    FreeMEF~\citep{qu2026freemef}           & N-OE & 20.03 & 0.8532 & 0.8327 & \best{22.45} & \best{0.8820} & 0.7176 \\
    AnyMEF (Dense)                          & N-OE & 17.94 & \best{0.8697} & 0.8284 & 19.92 & 0.8740 & 0.7477 \\
    AnyMEF (Min-Cover)                      & N-OE & \best{20.46} & 0.8601 & \best{0.8418} & 21.43 & 0.8515 & \best{0.7570} \\
    \bottomrule
  \end{tabular}
\end{figure*}

\begin{compactitemize}
    \item insensitive to small deviations in brightness, in contrast and in color;
    \item sensitive to texture, i.e., to the relative relationships among pixel intensities;
    \item sensitive to misalignment, such as a translation of a few pixels; and
    \item sensitive to common degradations such as blur and noise.
\end{compactitemize}

PSNR compares pixel intensities directly, so a legitimate difference in brightness or contrast is penalized strongly. SSIM decomposes into a luminance term, a contrast term and a structure term~\citep{wang2004ssim}, in which the former two terms measure similarity in local mean intensity and in local contrast. Moreover, to calculate PSNR and SSIM of a tonemapped image, the ground truth HDR image must first be converted into the LDR range using a specific tonemap: the choice of the tonemap strongly influences the metric results.

$\mathrm{TMQI}_S$~\citep{yeganeh2013tmqi} instead compares the output against the \emph{linear} HDR reference, and its dominant term is the normalized local cross-correlation between the two. Local contrast enters only through a visibility test, so it tolerates smoothly varying brightness, contrast and color differences that a different tone mapping introduces.

\paragraph{Illustration.} \cref{fig:metric-demo} renders one RealHDRV scene in seven ways. Panel (a) is the linear HDR ground truth, which is not a display image. Panel (b) is the standard tone mapping. Since it also serves as the reference for PSNR and SSIM, its PSNR is infinite and its SSIM is one. Panels (c) and (d) are two other tone mappings of the same input that differ slightly in brightness, and we regard both as valid MEF outputs. Panels (e)--(g) are (b) with a small translation, a slight blur and noise, respectively, all of which we regard as worse than (c) and (d).

The two families of metrics rank these images very differently. Among (c)--(g), PSNR ranks the blurred output (f) and noisy output (g) highest, and a valid tone mapping (d) lowest. SSIM likewise ranks the blurred output (f) first. Under $\mathrm{TMQI}_S$, the three valid outputs occupy the top three ranks.

\paragraph{PSNR and SSIM results.} \cref{tab:psnr-ssim} reports PSNR and SSIM on RealHDRV and DeepHDRVideo across the 2-OE, 2-UE, and N-OE protocols. AnyMEF achieves the highest $\mathrm{TMQI}_S$ across all protocols and the highest PSNR under 2-OE and 2-UE.

\section{Alignment details}
\label{app:alignment}

In this section, we describe how AnyMEF warps reference images to the anchor frame using pixel-wise optical flow estimated by RAFT~\citep{teed2020raft}, and how it copes with alignment errors. Assuming $A$ is the anchor image and $B$ is a reference image, we use the following strategies, in which 1, 2 and 4 follow UltraFusion~\citep{chen2025ultrafusion}.

\begin{figure*}[t]
  \centering
  \includegraphics[width=\textwidth]{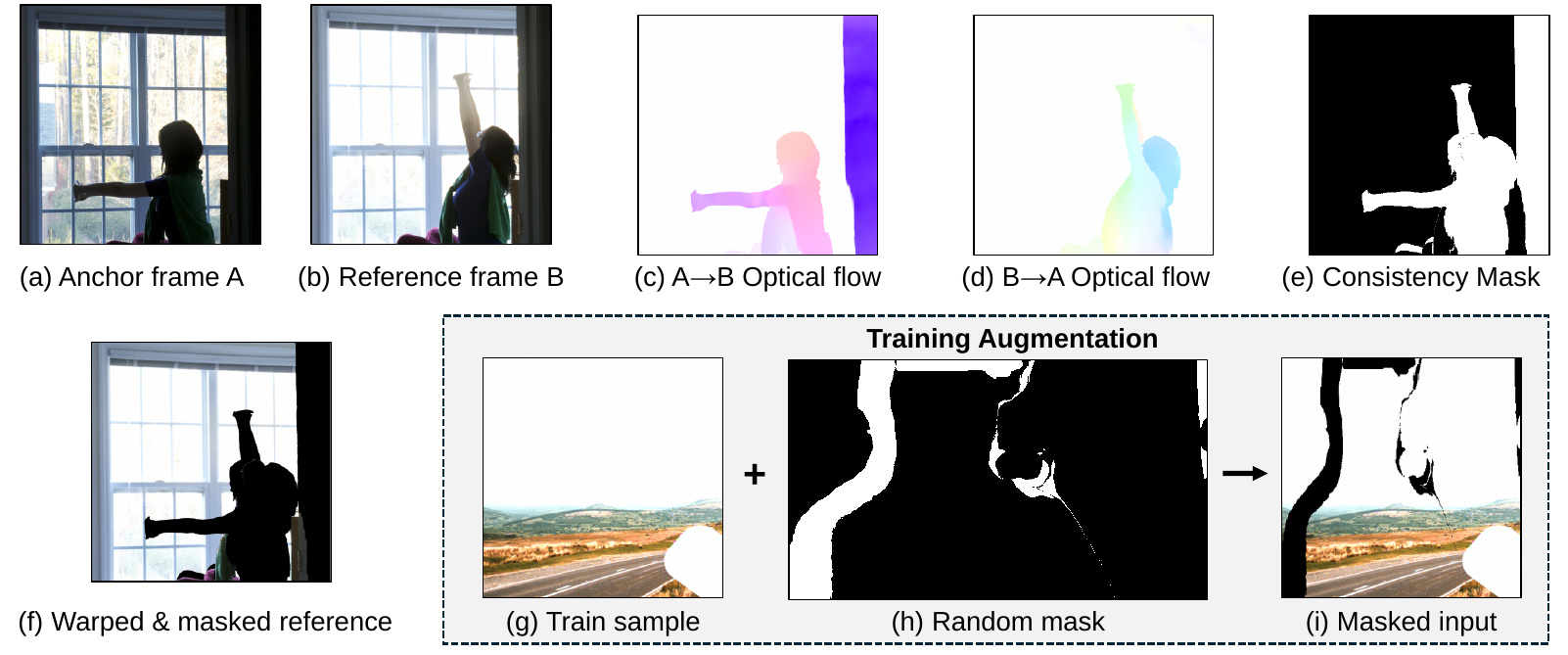}
  \caption{Examples of RAFT alignment and occlusion masks at training and test time.}
  \label{fig:raft-alignment}
\end{figure*}

\begin{enumerate}[leftmargin=1.5em, labelsep=0.4em, itemsep=0.25em]
    \item \textit{Exposure matching.} To cope with exposure differences, we match the histogram of $B$ to that of $A$ before feeding them to RAFT. The original $B$ is then warped with the predicted optical flow.
    \item \textit{Forward-backward consistency check.} We estimate both the flow from $A$ to $B$ and the flow from $B$ to $A$, and measure how far each pixel deviates from its original position after being mapped forward and then backward by the two flows. Pixels whose deviation exceeds $0.01\,(\lVert f_{A\to B}\rVert+\lVert f_{B\to A}\rVert)+2$ pixels, following UnFlow~\citep{meister2018unflow}, are regarded as occluded or unreliably aligned, and are masked black in the warped image.
    \item \textit{Masking in subarea selection and structure fusion.} Occluded pixels are excluded from the valid pixel set $\mathcal{V}_{i,s}$ during minimum coverage subarea selection (\cref{sec:token-selector}), and also receive zero weight in EAGF structure fusion (\cref{eq:eagf}). Since AnyMEF can take multiple warped images as references, each spatial area is likely to be non-occluded and well aligned in at least one of them.
    \item \textit{Training with occlusion masks.} Partially masked regions may still enter the backbone. To make AnyMEF robust to them, during training we apply random black occlusion masks to the non-anchor inputs with probability 0.75 per sample. The masks are sourced from real occlusion masks computed on the Vimeo-90K dataset~\citep{xue2019vimeo}, with random horizontal flipping.
\end{enumerate}

Note that AnyMEF is trained to cope with occlusion masks, but not explicitly trained to correct residual alignment errors. We attribute its robustness to such errors in practice to two factors: (1) most large alignment errors are filtered out by the consistency check; and (2) the anchor requires no warping, so the model always has a stable fallback when warping artifacts appear in the references. Examples of warped images and occlusion masks at training and test time are shown in \cref{fig:raft-alignment}. However, when a region of the anchor is occluded in all references, AnyMEF has no reliable reference information there and may produce blurry artifacts.

\section{Sensitivity of extracted attention to reference quality}
\label{app:attention-quality}

In this section, we verify that the extracted attention used in EAGF (\cref{eq:eagf}) reflects the quality of the reference content, through a controlled manipulation experiment: we degrade selected regions of a reference image and measure how the attention assigned to them changes.

\begin{figure*}[t]
  \centering
  \includegraphics[width=\textwidth]{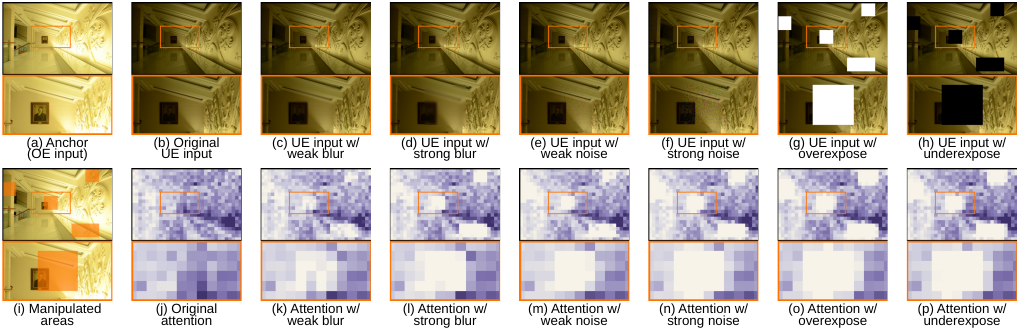}
  \caption{Qualitative example of the manipulation experiment on the \texttt{YellowHall} scene of MEFB (2-OE Dense). (a) Anchor (OE) input. (b) Original UE reference input. (c)--(h) UE reference inputs with six local degradations applied to the five manipulated $64\times 64$ regions. (i) Locations of the five manipulated regions (orange overlay). (j)--(p) Normalized reference attention share $w_{p,\mathrm{UE}}$ averaged over the last two backbone blocks without and with each manipulation, where darker purple indicates higher attention to the UE reference. Each panel shows the full frame on top and an enlarged crop of the orange box at the bottom.}
  \label{fig:qualitative-manipulation}
\end{figure*}

\paragraph{Protocol.} We conduct this experiment across all 100 scenes of MEFB under the 2-OE Dense protocol, where the OE image serves as the anchor and all tokens of the UE reference image are routed to the backbone without pre-filtering. For each scene, we randomly sample five non-overlapping $64\times64$ regions aligned to the $16\times 16$ subarea grid ($4\times 4 = 16$ tokens per region) on the UE reference image, and apply one of the following manipulations exclusively inside the five regions:
\begin{compactitemize}
    \item \textit{Baseline}: no manipulation.
    \item \textit{Gaussian blur} (weak / strong): Gaussian filtering applied to each RGB channel with $\sigma=1$ and a $5\times5$ kernel / $\sigma=2$ and a $9\times9$ kernel, simulating defocus blur.
    \item \textit{Gaussian noise} (weak / strong): zero-mean i.i.d.\ Gaussian noise with $\sigma=0.02$ / $\sigma=0.05$ added to each pixel and channel, where pixel values are in $[0,1]$.
    \item \textit{Overexposure} / \textit{Underexposure}: all pixels in the regions are set to white / black.
\end{compactitemize}
We then compute the normalized attention weight $w_{p,\mathrm{UE}}$ in \cref{eq:eagf} along the exact extraction and aggregation path used by EAGF (averaged over the heads of the last two backbone blocks and normalized across the input images), and average $w_{p,\mathrm{UE}}$ over all token positions $p$ inside the five manipulated regions across all 100 scenes.

\paragraph{Results.} As shown in \cref{tab:attention-manipulation}, every manipulation reduces the attention weight assigned to the manipulated regions, and stronger degradations lead to steeper reductions: severe information loss from over- or underexposure reduces the mean attention weight from $0.487$ to $0.139$ and $0.138$ (a reduction of over $71\%$). Since the manipulations change only the local quality of the selected regions while keeping all surrounding content fixed, this confirms that the extracted attention dynamically responds to reference quality. A qualitative example is shown in \cref{fig:qualitative-manipulation}.

\begin{table}[!htbp]
  \centering
  \caption{Average normalized attention weight $w_{p,\mathrm{UE}}$ inside the manipulated regions across all 100 scenes of MEFB (2-OE Dense), with relative reductions with respect to the baseline in parentheses.}
  \label{tab:attention-manipulation}
  \small
  \begin{tabular}{lc}
    \toprule
    Manipulation & Average attention weight \\
    \midrule
    Baseline                 & 0.4875 \\
    Gaussian blur (weak)     & 0.4112 ($-15.7\%$) \\
    Gaussian blur (strong)   & 0.3529 ($-27.6\%$) \\
    Gaussian noise (weak)    & 0.3851 ($-21.0\%$) \\
    Gaussian noise (strong)  & 0.3115 ($-36.1\%$) \\
    Overexposure             & 0.1396 ($-71.4\%$) \\
    Underexposure            & 0.1384 ($-71.6\%$) \\
    \bottomrule
  \end{tabular}
\end{table}

\section{Sequential fusion with two-image methods}
\label{app:sequential-fusion}

\begin{figure*}[t]
  \centering
  \includegraphics[width=\textwidth]{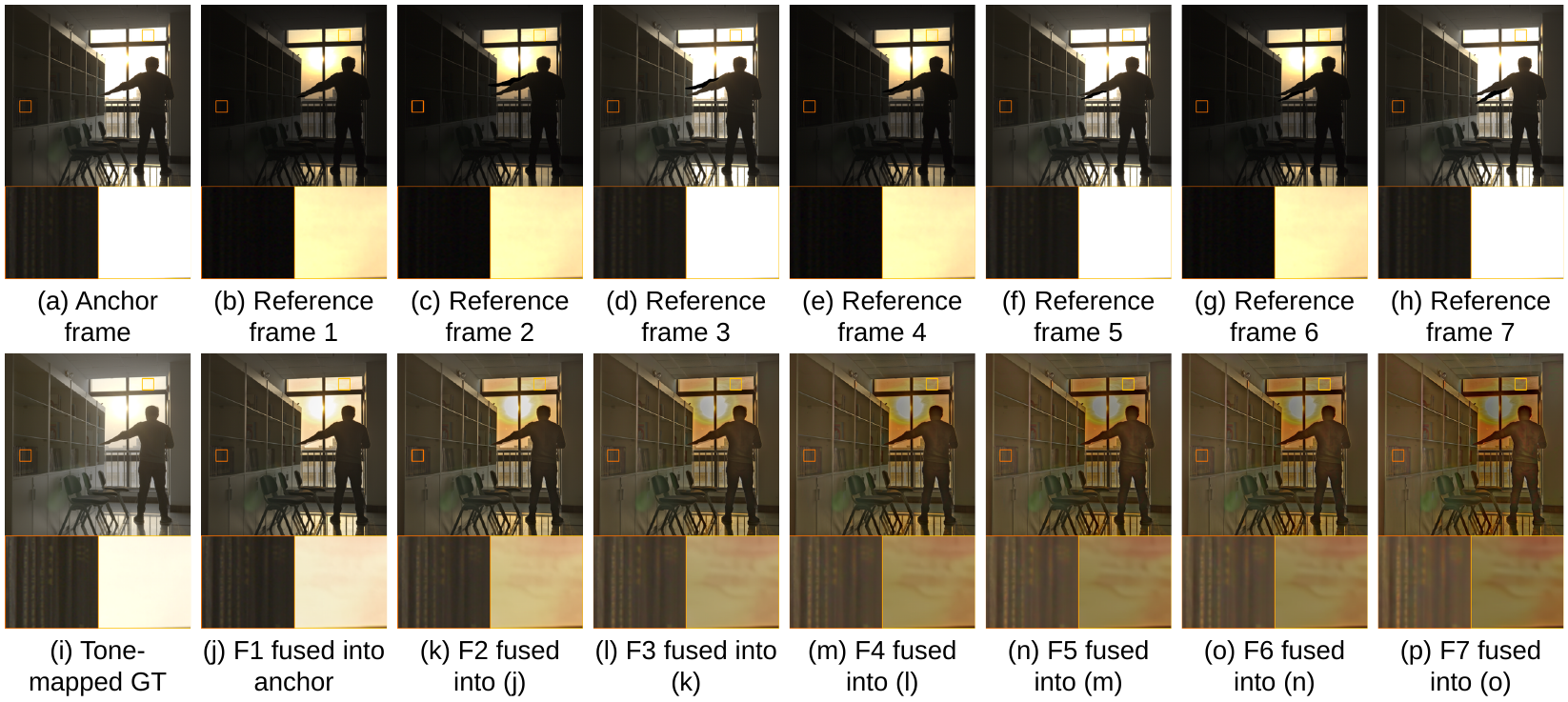}
  \caption{Sequential fusion with UltraFusion on a RealHDRV sequence. (a) The anchor frame. (b)--(h) The seven reference frames. (i) The tone-mapped ground truth. (j)--(p) The result after fusing the reference frames into the anchor one at a time. Accumulated color drift and artifacts can be observed. The crops at the bottom of each panel correspond to the orange and yellow boxes.}
  \label{fig:sequential-fusion-ultrafusion}
\end{figure*}

Several existing methods are designed for exactly two inputs. A natural way to apply them to more images is sequential fusion: at each step, the accumulated output of the previous step and the next reference image are fed to the model as a new two-image input, with the accumulated output playing the anchor role. In this section, we examine this strategy on RealHDRV, where $I_{4,\mathrm{OE}}$ is the anchor frame and the other seven frames are fused into it one at a time.

As shown in \cref{fig:sequential-fusion-ultrafusion}, feeding a synthesized image back into a model trained to take real photographs causes errors to accumulate across steps: geometric misalignment and radiometric errors made at one step are re-warped and re-encoded at the next step, so they compound rather than average out, and the input distribution drifts away from the two-image training distribution. In contrast, AnyMEF consumes all eight images in a single pass without error accumulation.

\section{Pre-VAE canvas fill color analysis}
\label{app:canvas-fill}

\begin{table*}[t]
  \centering
  \caption{Standalone frozen-VAE reconstruction error ($\text{VAE MSE}$, in units of $10^{-4}$) and end-to-end evaluation after full two-stage training (under the N-OE Min-Cover protocol) across four pre-VAE canvas fill colors on RealHDRV and DeepHDRVideo.}
  \label{tab:appendix_canvas_fill}
  \footnotesize
  \setlength{\tabcolsep}{4.5pt}
  \fitwidth{%
  \begin{tabular}{llcccccccc}
    \toprule
    \multirow{2}{*}{Canvas Fill} & \multirow{2}{*}{RGB Value} & \multicolumn{4}{c}{RealHDRV} & \multicolumn{4}{c}{DeepHDRVideo} \\
    \cmidrule(lr){3-6}\cmidrule(lr){7-10}
    & & VAE MSE$\downarrow$ & $\mathrm{TMQI}_{S}$$\uparrow$ & MUSIQ$\uparrow$ & HyperIQA$\uparrow$ & VAE MSE$\downarrow$ & $\mathrm{TMQI}_{S}$$\uparrow$ & MUSIQ$\uparrow$ & HyperIQA$\uparrow$ \\
    \midrule
    Black (Ours) & $(0, 0, 0)$       & 2.692 & \best{0.8418} & 74.56 & 0.7153 & 1.677 & \best{0.7570} & 74.25 & 0.6791 \\
    Gray         & $(128, 128, 128)$ & \best{2.271} & 0.8295 & \best{75.18} & \best{0.7218} & \best{1.499} & 0.7372 & \best{75.01} & \best{0.6867} \\
    White        & $(255, 255, 255)$ & 4.677 & 0.8284 & 75.13 & 0.7195 & 2.362 & 0.7410 & 74.64 & 0.6811 \\
    Optimal      & $(3, 10, 89)$     & 3.457 & 0.8346 & 74.81 & 0.7172 & 2.388 & 0.7415 & 74.41 & 0.6802 \\
    \bottomrule
  \end{tabular}%
  }
\end{table*}

When applying subarea selection prior to VAE encoding, unselected and optical-flow-invalid regions must be filled with a background color to form a rectangular image canvas. We conduct a controlled study on this fill color (\cref{tab:appendix_canvas_fill}): for each candidate, we evaluate both its standalone impact as surrounding context on the frozen-VAE encode-decode reconstruction error of retained subareas, and its end-to-end performance after full two-stage training. Beyond standard black $(0,0,0)$, gray $(128,128,128)$, and white $(255,255,255)$, we also optimize a learnable global RGB color on the Unsplash-Lite training set by backpropagating the retained-subarea sRGB reconstruction MSE through the frozen VAE encoder and decoder under our training subarea dropout masks, which converges to a deep navy color ${\setlength{\fboxsep}{0pt}\fbox{\textcolor{optfillblue}{\rule{0.65em}{0.65em}}}}\;\mathrm{RGB}(3, 10, 89)$. However, the optimality of this learned color on natural training images does not generalize to real multi-exposure reference frames, and \cref{tab:appendix_canvas_fill} further shows that a lower standalone VAE reconstruction error (e.g., Gray) does not necessarily translate into higher structural fidelity after end-to-end training, likely because the finetuned backbone can adapt to boundary latent shifts. Ultimately, we select black $(0,0,0)$ as our default fill color due to our preference for structural fidelity ($\mathrm{TMQI}_{S}$).

\end{document}